\documentclass[12pt, a4paper]{article}

\usepackage[utf8]{inputenc}
\usepackage[T1]{fontenc}
\usepackage{amsmath, amssymb}
\usepackage{graphicx}
\usepackage{booktabs}
\usepackage{array}
\usepackage{multirow}
\usepackage{hyperref}
\usepackage{geometry}
\usepackage{setspace}
\usepackage{caption}
\usepackage{subcaption}
\usepackage{authblk}
\usepackage{abstract}
\usepackage{enumitem}
\usepackage{xcolor}
\usepackage{float}
\usepackage{placeins}
\usepackage{cite}
\usepackage{multirow}
\usepackage{tikz}
\usetikzlibrary{shapes.geometric, arrows.meta, positioning, fit, backgrounds}
\hypersetup{
  colorlinks=true,
  linkcolor=blue,
  citecolor=blue,
  urlcolor=blue
}

\title{\textbf{
EpiSTAGE-Net: An Epidemic Spatial–Temporal Age-aware Graph Network for Direct Multi-Horizon Forecasting
}}

\author[1,2]{\textbf{Samra Sana}}
\affil[1]{Center for Nonlinear and Complex Systems, Universit\`a degli Studi dell'Insubria, Como, Italy}
\affil[2]{ Data Science Institute, Hasselt University, Hasselt, Belgium}
\affil[ ]{\small Correspondence: \href{mailto:samra.sana@studenti.uninsubria.it}
{samra.sana@studenti.uninsubria.it}}

\date{August 2026}

\begin{document}
\maketitle
\begin{abstract}
Reliable short-term epidemic forecasting requires models that capture temporal disease dynamics while accounting for heterogeneity across population groups and geographical settings. We propose \textbf{EpiSTAGE-Net}, an Epidemic Spatial--Temporal Age-aware Graph Network for direct multi-horizon forecasting of age-specific COVID-19 notification rates across European countries. EpiSTAGE-Net represents six epidemiological age groups as graph nodes and employs graph-based message passing to learn dependencies among their epidemic trajectories. Temporal
representations are learned from the preceding 12 weeks of surveillance data, while country and temporal embeddings provide contextual information for heterogeneous national epidemic patterns. The model jointly predicts notification rates for all six age groups over the subsequent four weeks using a direct multi-horizon strategy, avoiding recursive propagation of
prediction errors. The framework was evaluated using a chronological split of weekly age-stratified surveillance data from 22 European countries, with the complete 2023 period held out for testing. EpiSTAGE-Net was compared with persistence, recurrent GRU and LSTM baselines. On the held-out test set,
EpiSTAGE-Net achieved an MAE of 24.158, an RMSE of 49.366, and an
$R^2$ of 0.690, outperforming the evaluated baselines. Stratified analyses revealed substantial heterogeneity across countries and age groups, while forecast-horizon analysis showed that EpiSTAGE-Net retained predictive skill as the forecasting interval increased and provided a clearer advantage over persistence at longer horizons. These findings demonstrate the potential of combining temporal learning with age-structured graph representations for multi-country, age-specific epidemic forecasting.
\end{abstract}


\section{Introduction}
\label{sec:introduction}
Reliable short-term epidemic forecasting is important for public-health preparedness, resource allocation, and early identification of changes in disease burden. The COVID-19 pandemic nevertheless demonstrated the difficulty of this task: epidemic trajectories are shaped by temporal dynamics, demographic heterogeneity, behavioural changes, and substantial
variation across geographical settings. Large-scale forecasting initiatives have further shown that predictive performance can vary considerably across locations and forecast horizons, highlighting the difficulty of producing robust forecasts across heterogeneous populations
\cite{reich2019collaborative,sherratt2023predictive}.
Classical compartmental models, including the
susceptible--infectious--recovered (SIR) and
susceptible--exposed--infectious--recovered (SEIR) frameworks, provide interpretable mathematical descriptions of epidemic transmission \cite{kermack1927contribution}. Their predictive application, however, requires assumptions regarding transmission processes and the estimation of epidemiological parameters that may vary across populations and over time.
Data-driven approaches provide a complementary strategy by learning predictive patterns directly from observed epidemic trajectories. Recurrent architectures such as long short-term memory (LSTM) and gated recurrent unit
(GRU) networks \cite{hochreiter1997long,cho2014learning} are well suited to capturing temporal dependencies, but conventional recurrent formulations do not explicitly represent relational structure among epidemiological subpopulations.

Graph neural networks (GNNs) provide a natural framework for addressing such relational structure by allowing information to propagate between interacting entities \cite{kipf2017semi,velickovic2018graph}. Combining
graph representation learning with temporal modelling has led to
spatio-temporal graph neural networks (STGNNs), which have demonstrated strong performance in forecasting systems characterized by coupled relational and temporal dependencies
\cite{li2018dcrnn,yu2018stgcn}. More broadly, recent developments in multivariate time-series forecasting have increasingly combined recurrent, graph-based, and attention-based representations to capture complex temporal
dependencies \cite{benidis2022deep,lim2021temporal,liao2026deep}.

These developments have motivated several graph-based approaches to epidemic forecasting. Gao et al.~\cite{gao2021stan} proposed the Spatio-Temporal Attention Network (STAN), combining graph attention with temporal information for pandemic prediction. STG-Net integrates multivariate spatial and temporal
information for COVID-19 forecasting \cite{song2023stgnet}, while dynamic adaptive and multi-scale architectures have been developed to capture evolving or hierarchical epidemic relationships \cite{dynamicadaptive2023,qiu2024msgnn}. Croft
et al.~\cite{croft2023forecasting} similarly combine recurrent temporal modelling with graph attention to forecast SARS-CoV-2 infections across Dutch municipalities. Collectively, these studies demonstrate the value of incorporating relational structure into epidemic forecasting.

Most existing epidemic STGNN formulations, however, primarily construct graphs over \emph{geographical} units such as counties, municipalities, states, or regions. Epidemic heterogeneity also exists within populations, particularly across age groups. Differences in contact behaviour, exposure, susceptibility, and surveillance patterns can produce markedly different
age-specific epidemic trajectories. Empirical contact studies have
demonstrated strong age-dependent structure in human mixing patterns, providing an epidemiological basis for modelling demographic groups as interacting rather than independent populations
\cite{mossong2008social,prem2017projecting,prem2021projecting}.
At the same time, a forecasting framework trained jointly across countries must account for geographical heterogeneity while learning demographic relationships that may be shared across populations. This motivates a complementary graph formulation in which epidemiological age groups define the interacting nodes, while country-specific context is represented separately. 
To address this problem, we propose
\textbf{Epi-STAGE-Net (Epidemic Spatio-Temporal Age Graph Network)}, an age-structured graph neural forecasting framework for multi-country, multi-horizon epidemic prediction. Epi-STAGE-Net represents six epidemiological age groups as graph nodes and learns their dependencies through attention-based message passing.
The resulting age-aware representations are propagated temporally and combined with country- and time-specific contextual embeddings. Given the preceding 12 weeks of
age-stratified surveillance observations, the model directly predicts notification rates for all six age groups over the subsequent four weeks. All forecast horizons are estimated jointly rather than recursively, following a direct multi-horizon formulation \cite{lim2021temporal,benidis2022deep}.
A central objective of this study is to determine whether explicit
cross-age relational learning improves forecasting beyond temporal
modelling alone, while retaining the ability to accommodate heterogeneous epidemic trajectories across European countries. We therefore evaluate Epi-STAGE-Net using a chronologically held-out 2023 test period across 22 countries and six epidemiological age groups. Performance is examined not only at the aggregate level, but also by country, age group, and forecast horizon, and is compared with persistence, GRU, and LSTM baselines under the same forecasting formulation.

\begin{figure}[H]
    \centering
    \includegraphics[width=0.88\textwidth]{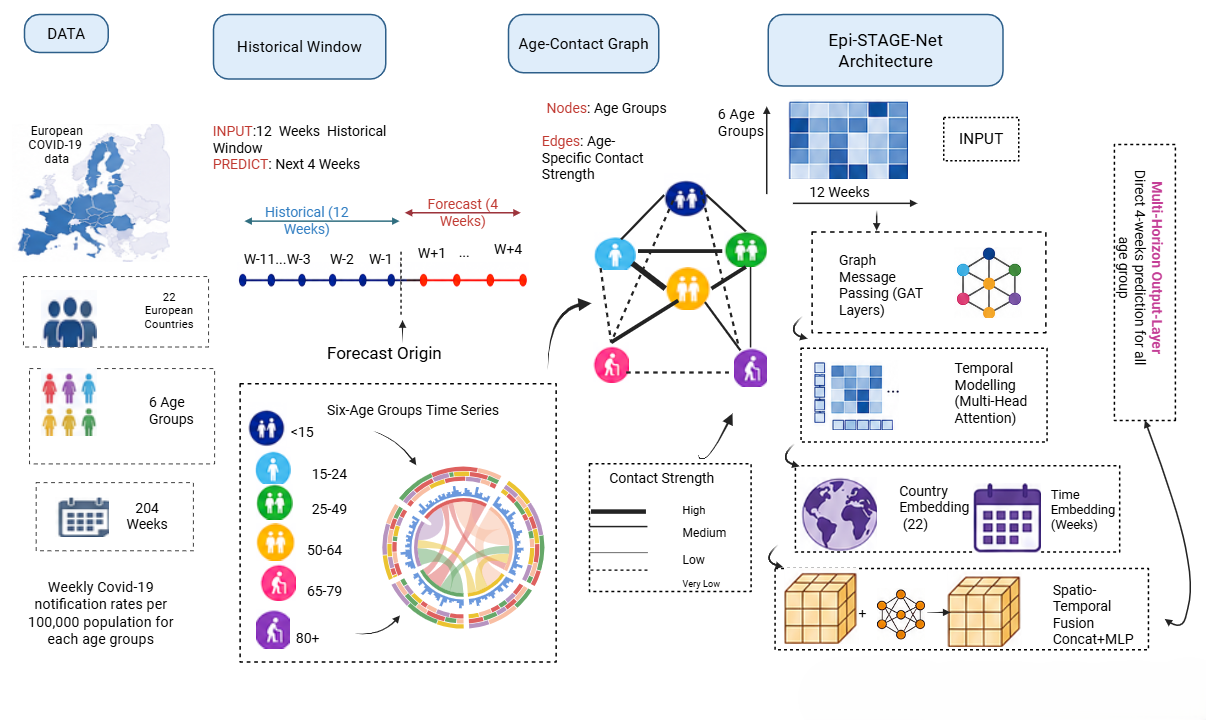}
    \caption{Overview of the proposed Epi-STAGE-Net framework.
    Age-stratified epidemiological observations are organized as temporal sequences and represented through an age-group interaction graph. Attention-based graph message passing captures dependencies between age groups, while temporal modelling and country- and time-specific embeddings provide contextual information. The resulting representation
    is used to directly predict epidemic activity over the next four weeks for all six age groups.}
    \label{fig:framework}
\end{figure}

The main contributions of this work are summarized as follows:

\begin{itemize}

    \item \textbf{Age-structured graph formulation.}
    We formulate epidemic forecasting as a graph-learning problem in which epidemiological age groups constitute interacting nodes, enabling cross-age dependencies to be learned through graph message passing rather than treating each demographic trajectory independently.

    \item \textbf{Country-aware spatio-temporal architecture.}
    We introduce Epi-STAGE-Net, which integrates dynamic age-group graph interactions, temporal modelling, and country- and time-specific contextual embeddings within a shared forecasting framework for heterogeneous European epidemic trajectories.

    \item \textbf{Direct multi-horizon forecasting.}
    The framework jointly predicts notification rates for all six age groups over the subsequent four weeks from a 12-week historical window, avoiding recursive rollout and enabling explicit analysis of forecasting performance across increasing horizons.

    \item \textbf{Multi-country and stratified evaluation.}
    The framework is evaluated across 22 European countries and six epidemiological age groups using a held-out 2023 test period, with performance characterized at the overall, country, age-group, and forecast-horizon levels.

    \item \textbf{Controlled baseline comparison and robustness analysis.}
    Epi-STAGE-Net is compared with persistence, GRU, and LSTM baselines under a common forecasting protocol, while repeated training with multiple random seeds is used to assess the stability of the resulting forecasts.

\end{itemize}
An overview of the complete forecasting pipeline and the proposed Epi-STAGE-Net architecture is presented in Fig.~\ref{fig:framework}.
\FloatBarrier
The remainder of this paper is organized as follows.
Section~\ref{sec:data} describes the surveillance data, preprocessing procedure, and forecasting problem. Section~\ref{sec:methodology} introduces the Epi-STAGE-Net architecture. Section~\ref{sec:experiments} presents the experimental setup and baseline models. Section~\ref{sec:results} reports the forecasting results and stratified analyses. Section~\ref{sec:discussion} discusses the principal
findings, limitations, and implications, and
Section~\ref{sec:conclusion} concludes the paper.

\section{Data and Forecasting Problem}
\label{sec:data}

\subsection{European COVID-19 Surveillance Data}
\label{subsec:data}

We use weekly age-stratified COVID-19 surveillance data from 22 European
countries obtained from the European Centre for Disease Prevention and
Control (ECDC) \cite{ecdc_age_covid}. The records span epidemiological
week 2020-W01 through 2023-W47 and contain COVID-19 notification rates
for six age groups,
\[
\mathcal{A}
=
\{<15,\;15\text{--}24,\;25\text{--}49,\;50\text{--}64,\;
65\text{--}79,\;\geq80\},
\qquad A=6.
\]

Let $\mathcal{C}=\{1,\ldots,C\}$ denote the set of countries, with
$C=22$, and let $t$ index epidemiological weeks. For country
$c\in\mathcal{C}$, the epidemic state at week $t$ is represented by

\begin{equation}
\mathbf{x}_{c,t}
=
\left[
x_{c,t}^{(1)},\ldots,x_{c,t}^{(A)}
\right]^{\top}
\in\mathbb{R}_{\geq0}^{A},
\qquad A=6,
\label{eq:weekly_state}
\end{equation}

where $x_{c,t}^{(a)}$ denotes the reported notification rate for age
group $a$. The complete surveillance panel can therefore be viewed as

\begin{equation}
\mathcal{X}\in\mathbb{R}^{C\times T\times A}.
\label{eq:data_tensor}
\end{equation}
Retaining the demographic stratification allows the model to learn
age-specific temporal dynamics and dependencies between population
groups rather than reducing each country to a single aggregated epidemic curve. This representation is consistent with age-structured epidemiological modelling, in which heterogeneous mixing between demographic groups can substantially influence infectious-disease dynamics \cite{mossong2008social,prem2017projecting}.

\subsection{Preprocessing and Chronological Split}
\label{subsec:preprocessing}

Notification rates differ substantially in scale across countries and age
groups. We therefore applied a $\log(1+x)$ transformation followed by
country--age-specific standardization. Importantly, all normalization
statistics were estimated exclusively from the training period.

For each country $c$ and age group $a$, the transformed input is

\begin{equation}
\widetilde{x}_{c,t}^{(a)}
=
\frac{
\log(1+x_{c,t}^{(a)})-\mu_{c,a}
}{
\sigma_{c,a}+\varepsilon
},
\label{eq:normalization}
\end{equation}

where $\mu_{c,a}$ and $\sigma_{c,a}$ are respectively the mean and
standard deviation of $\log(1+x_{c,t}^{(a)})$ calculated over the
training period only. The same statistics were applied unchanged to the
validation and test sets, preventing information from future observations
from entering preprocessing.

Missing observations were represented using a binary observation mask.
Short internal gaps of at most two consecutive weeks were linearly
interpolated, whereas longer gaps and leading or trailing missing periods
remained unobserved. An additional indicator distinguished interpolated
values from originally reported observations.

To emulate prospective forecasting and prevent temporal leakage, the data
were divided chronologically as follows:

\begin{equation}
\begin{aligned}
\mathcal{T}_{\mathrm{train}}
    &: \text{2020-W01--2022-W26},\\
\mathcal{T}_{\mathrm{val}}
    &: \text{2022-W27--2022-W52},\\
\mathcal{T}_{\mathrm{test}}
    &: \text{2023-W01--2023-W47}.
\end{aligned}
\label{eq:data_split}
\end{equation}

The training period was used for parameter estimation, the validation
period for model selection and early stopping, and the complete available
2023 period was reserved for final evaluation.

\subsection{Forecasting Problem}
\label{subsec:forecasting_problem}

Forecasting examples were constructed independently for each country using
sliding temporal windows. Let $L=12$ denote the historical look-back
period and $H=4$ the prediction horizon. For country $c$ and forecast
origin $t$, the model receives

\begin{equation}
\mathbf{X}_{c,t}
=
\left[
\widetilde{\mathbf{x}}_{c,t-L+1},
\ldots,
\widetilde{\mathbf{x}}_{c,t}
\right]^{\top}
\in\mathbb{R}^{12\times6},
\label{eq:input_window}
\end{equation}

and predicts

\begin{equation}
\mathbf{Y}_{c,t}
=
\left[
\mathbf{x}_{c,t+1},
\ldots,
\mathbf{x}_{c,t+H}
\right]^{\top}
\in\mathbb{R}^{4\times6}.
\label{eq:target_window}
\end{equation}

A forecasting window was assigned to a particular data partition only when
all four target weeks belonged to that partition, thereby preventing
targets from crossing the training--validation or validation--test
boundaries.

More generally, Epi-STAGE-Net learns a parameterized mapping

\begin{equation}
\widehat{\mathbf{Y}}_{c,t}
=
f_{\theta}
\left(
\mathbf{X}_{c,t},
\mathbf{M}_{c,t},
c,
\boldsymbol{\tau}_{t}
\right)
\in\mathbb{R}^{4\times6},
\label{eq:forecast_function}
\end{equation}

where $\mathbf{M}_{c,t}$ contains observation information associated with
the historical sequence, $c$ identifies the country, and
$\boldsymbol{\tau}_{t}$ denotes temporal covariates.

Thus, the forecasting task can be summarized as

\begin{equation}
\underbrace{
\mathbf{X}_{c,t}\in\mathbb{R}^{12\times6}
}_{\text{12-week history}}
\quad
\xrightarrow{\quad f_{\theta}\quad}
\quad
\underbrace{
\widehat{\mathbf{Y}}_{c,t}\in\mathbb{R}^{4\times6}
}_{\text{Weeks 1--4 forecast}}.
\label{eq:forecast_problem}
\end{equation}

Epi-STAGE-Net follows a \emph{direct multi-horizon} strategy: all four future weeks are predicted jointly from the same historical window rather than recursively feeding earlier predictions back into the model. Such multi-horizon formulations allow future prediction steps to be learned jointly and avoid explicit recursive propagation of forecast errors
\cite{lim2021temporal,benidis2022deep}. The architecture implementing this mapping is introduced in Section~\ref{sec:methodology}.

\section{Epi-STAGE-Net Methodology}
\label{sec:methodology}

Epi-STAGE-Net is a country-aware spatio-temporal graph neural network for direct multi-horizon forecasting of age-stratified epidemic activity. The architecture follows the broader principle of combining relational graph representations with temporal sequence modelling, an approach that has proved effective for forecasting dynamically evolving graph-structured systems \cite{li2018dcrnn,yu2018stgcn}. Given 12 weeks of historical observations for six age groups, the model learns age-to-age dependencies through graph attention, propagates these
representations through time using recurrent updates, incorporates country and temporal context, and jointly predicts the subsequent four weeks for all age groups. The complete architecture is illustrated in
Fig.~\ref{fig:framework}.

\subsection{Input Representation and Age Graph}
\label{subsec:input_graph}

Let $\mathcal{G}=(\mathcal{V},\mathcal{E})$ denote the age-interaction
graph, with
$\mathcal{V}=\{v_1,\ldots,v_A\}$ and $A=6$, where each node corresponds
to one epidemiological age group. The graph is fully connected, allowing
every age group to exchange information with every other group. No fixed
age-pair interaction strengths are imposed; instead, effective
dependencies are learned dynamically through attention.

For country $c$, historical week $\tau$, and age group $a$, let
$\mathbf{x}_{c,\tau,a}\in\mathbb{R}^{F}$ denote the node-level input
features, with $F=5$. These features are augmented with a two-dimensional
temporal representation $\boldsymbol{\tau}_{\tau}$ and a trainable
country embedding $\mathbf{e}^{C}_{c}\in\mathbb{R}^{8}$:

\begin{equation}
\mathbf{u}_{c,\tau,a}
=
\mathbf{x}_{c,\tau,a}
\,\Vert\,
\boldsymbol{\tau}_{\tau}
\,\Vert\,
\mathbf{e}^{C}_{c},
\label{eq:node_input}
\end{equation}

where $\Vert$ denotes concatenation. The combined representation is
projected into a $d=48$ dimensional latent space,

\begin{equation}
\mathbf{p}_{c,\tau,a}
=
\mathbf{W}_{2}
\operatorname{Dropout}
\left[
\operatorname{SiLU}
\left(
\mathbf{W}_{1}\mathbf{u}_{c,\tau,a}+\mathbf{b}_{1}
\right)
\right]
+\mathbf{b}_{2}.
\label{eq:input_projection}
\end{equation}

Each node additionally receives a trainable age embedding
$\mathbf{e}^{A}_{a}\in\mathbb{R}^{48}$, allowing the shared architecture
to retain age-group identity.

\subsection{Dynamic Age-Graph Attention}
\label{subsec:graph_attention}

To allow the contribution of neighbouring age groups to vary according to their latent epidemic states, Epi-STAGE-Net employs an attention-based graph aggregation mechanism. Attention-based message passing provides a flexible alternative to assigning fixed and uniform weights to neighbouring graph nodes \cite{velickovic2018graph}. Graph interaction and temporal updating are interleaved at every historical week. Let $\mathbf{h}_{c,\tau-1,a}$ denote the recurrent state
of age group $a$ from the preceding week. The representation supplied to
the graph-attention layer is

\begin{equation}
\mathbf{s}_{c,\tau,a}
=
\mathbf{p}_{c,\tau,a}
+
\mathbf{h}_{c,\tau-1,a}
+
\mathbf{e}^{A}_{a}.
\label{eq:graph_input}
\end{equation}

Queries, keys, and values are obtained as
$\mathbf{q}_{i}=\mathbf{W}_{Q}\mathbf{s}_{i}$,
$\mathbf{k}_{j}=\mathbf{W}_{K}\mathbf{s}_{j}$, and
$\mathbf{v}_{j}=\mathbf{W}_{V}\mathbf{s}_{j}$, where country and time
indices are omitted for clarity. For an ordered pair of age groups
$(i,j)$, the attention coefficient is

\begin{equation}
\alpha_{ij}^{(\tau)}
=
\frac{
\exp\!\left(
\mathbf{q}_{i}^{\top}\mathbf{k}_{j}/\sqrt{d}
\right)
}{
\displaystyle
\sum_{k=1}^{A}
\exp\!\left(
\mathbf{q}_{i}^{\top}\mathbf{k}_{k}/\sqrt{d}
\right)
}.
\label{eq:attention_weights}
\end{equation}

The graph message received by age group $i$ is therefore

\begin{equation}
\mathbf{m}_{c,\tau,i}
=
\sum_{j=1}^{A}
\alpha_{ij}^{(\tau)}
\mathbf{v}_{c,\tau,j},
\label{eq:message_passing}
\end{equation}

followed by a residual transformation and normalization,

\begin{equation}
\mathbf{g}_{c,\tau,i}
=
\operatorname{SiLU}
\left[
\operatorname{LayerNorm}
\left(
\mathbf{s}_{c,\tau,i}
+
\mathbf{W}_{O}\mathbf{m}_{c,\tau,i}
+
\mathbf{b}_{O}
\right)
\right].
\label{eq:graph_update}
\end{equation}

Because $\alpha_{ij}^{(\tau)}$ depends on the latent epidemic state at
week $\tau$, the effective interaction between two age groups can vary
over time even though the underlying graph connectivity is fixed.

\subsection{Temporal Propagation}
\label{subsec:temporal_dynamics}

After graph interaction at each historical week, the resulting
age-specific representation updates a recurrent state through a gated recurrent unit (GRU) \cite{cho2014learning}:

\begin{equation}
\mathbf{h}_{c,\tau,a}
=
\operatorname{GRUCell}
\left(
\mathbf{g}_{c,\tau,a},
\mathbf{h}_{c,\tau-1,a}
\right),
\qquad
\mathbf{h}_{c,0,a}=\mathbf{0}.
\label{eq:gru_update}
\end{equation}

The GRU parameters are shared across all six age groups and use the same
hidden dimension $d=48$. Repeating the graph-attention and recurrent
updates over the $L=12$ historical weeks produces

\begin{equation}
\mathbf{H}_{c,t}
=
\left[
\mathbf{h}_{c,t,1},
\ldots,
\mathbf{h}_{c,t,A}
\right]^{\top}
\in\mathbb{R}^{A\times48},
\label{eq:final_hidden}
\end{equation}

which summarizes the temporal evolution and learned cross-age interactions
for each demographic group.

\subsection{Context-Aware Multi-Horizon Decoder}
\label{subsec:decoder}

The decoder additionally conditions forecasts on the temporal context of
the prediction period. Let

\begin{equation}
\mathbf{T}^{+}_{t}
=
\left[
\boldsymbol{\tau}_{t+1},
\ldots,
\boldsymbol{\tau}_{t+H}
\right]^{\top}
\in\mathbb{R}^{4\times2}
\label{eq:future_time}
\end{equation}

denote the temporal representations of the four future weeks. These
features are jointly encoded as

\begin{equation}
\mathbf{f}_{t}
=
\operatorname{Dropout}
\left[
\operatorname{SiLU}
\left(
\mathbf{W}_{T}\operatorname{vec}(\mathbf{T}^{+}_{t})
+\mathbf{b}_{T}
\right)
\right]
\in\mathbb{R}^{48}.
\label{eq:future_encoder}
\end{equation}

For each age group $a$, the final recurrent representation, future-time
encoding, and country embedding are concatenated,

\begin{equation}
\mathbf{d}_{c,t,a}
=
\mathbf{h}_{c,t,a}
\,\Vert\,
\mathbf{f}_{t}
\,\Vert\,
\mathbf{e}^{C}_{c}
\in\mathbb{R}^{104}.
\label{eq:decoder_input}
\end{equation}

A feed-forward decoder then jointly produces the four future values,

\begin{equation}
\widehat{\mathbf{y}}_{c,t,a}
=
\mathbf{W}_{D2}
\operatorname{Dropout}
\left[
\operatorname{SiLU}
\left(
\mathbf{W}_{D1}\mathbf{d}_{c,t,a}
+\mathbf{b}_{D1}
\right)
\right]
+\mathbf{b}_{D2}
\in\mathbb{R}^{4}.
\label{eq:decoder}
\end{equation}

Stacking predictions over all six age groups gives

\begin{equation}
\widehat{\mathbf{Y}}_{c,t}
=
\left[
\widehat{\mathbf{y}}_{c,t,1},
\ldots,
\widehat{\mathbf{y}}_{c,t,A}
\right]
\in\mathbb{R}^{4\times6}.
\label{eq:final_output}
\end{equation}

Thus, Epi-STAGE-Net produces all $4\times6=24$ age- and
horizon-specific forecasts in a single forward pass. No predicted value
is recursively returned as input for a subsequent horizon.
\section{Experimental Setup}
\label{sec:experiments}

All models were evaluated under the chronological forecasting protocol
described in Section~\ref{sec:data}. Each forecasting sample uses a
12-week historical window to predict the subsequent four weeks, and the
complete 2023 test period remained independent of model training,
hyperparameter selection, and early stopping.

\subsection{Training Configuration}
\label{subsec:training}

The final Epi-STAGE-Net configuration is summarized in
Table~\ref{tab:configuration}. Model parameters were optimized using
AdamW \cite{loshchilov2019decoupled} with an initial learning rate of
$5\times10^{-4}$ and weight decay of $10^{-4}$. A
ReduceLROnPlateau scheduler reduced the learning rate by a factor of
$0.5$ when the validation objective did not improve for four consecutive
epochs, with a minimum learning rate of $10^{-6}$. Gradients were clipped
to a maximum norm of $1.0$ to improve optimization stability.

Model selection was based exclusively on validation performance. The
checkpoint achieving the lowest validation loss was retained for final
evaluation, and training was terminated when the validation objective
failed to improve by more than $10^{-6}$ for eight consecutive epochs.

To assess sensitivity to random initialization, Epi-STAGE-Net was trained
independently using three random seeds,
$\mathcal{S}=\{42,7,123\}$. Unless otherwise stated, the main forecasting
analyses use the ensemble mean

\begin{equation}
\widehat{y}_{c,t,h,a}^{\,\mathrm{ens}}
=
\frac{1}{|\mathcal{S}|}
\sum_{s\in\mathcal{S}}
\widehat{y}_{c,t,h,a}^{(s)},
\label{eq:ensemble}
\end{equation}

where $c$, $t$, $h$, and $a$ denote country, forecast origin, forecast
horizon, and age group, respectively. Variability across the three
independently trained models is additionally reported in the stratified
analyses.

\subsection{Epidemic-Aware Training Objective}
\label{subsec:training_objective}

Epidemic surveillance series are characterized by substantial variation
in scale, with extended periods of relatively low activity interspersed
with shorter periods of elevated notification rates. To balance these
regimes while encouraging the model to reproduce short-term epidemic
changes, Epi-STAGE-Net was optimized using the composite objective

\begin{equation}
\mathcal{L}
=
\mathcal{L}_{\mathrm{log}}
+
0.20\,\mathcal{L}_{\mathrm{rel}}
+
0.10\,\mathcal{L}_{\Delta}.
\label{eq:total_loss}
\end{equation}

The first component is an outbreak-weighted Huber loss evaluated in
standardized log-rate space,

\begin{equation}
\mathcal{L}_{\mathrm{log}}
=
\frac{
\sum_i m_i w_i
\ell_{\delta}(\widehat{z}_i-z_i)
}{
\sum_i m_i w_i
},
\qquad
w_i
=
\min
\left[
5,\,
1+
2\frac{\log(1+y_i)}
{\overline{\log(1+y)}_{\mathrm{train}}}
\right],
\label{eq:weighted_huber}
\end{equation}

where $z_i$ and $\widehat{z}_i$ denote the standardized log-transformed
target and prediction, respectively, $m_i$ is the observation mask, and
$\ell_{\delta}$ denotes the Huber loss with $\delta=1$. The weighting
increases the contribution of observations associated with elevated
epidemic activity while limiting excessively large weights.

The second component penalizes relative errors on the original
notification-rate scale,

\begin{equation}
\mathcal{L}_{\mathrm{rel}}
=
\frac{
\sum_i
m_i
\dfrac{|\widehat{y}_i-y_i|}{y_i+25}
}{
\sum_i m_i
},
\label{eq:relative_loss}
\end{equation}

where the additive constant prevents instability when observed
notification rates are close to zero.

Finally, the change-based component encourages the predicted change from
the most recent observation to reproduce the corresponding observed
epidemic change,

\begin{equation}
\mathcal{L}_{\Delta}
=
\frac{
\sum_i m_i
\ell_{\delta}
\left(
\frac{\widehat{y}_i-y_{i,0}}{100}
-
\frac{y_i-y_{i,0}}{100}
\right)
}{
\sum_i m_i
},
\label{eq:change_loss}
\end{equation}

where $y_{i,0}$ denotes the most recent observed notification rate in the
corresponding historical window. The three components therefore provide
complementary supervision: robust outbreak-sensitive learning,
scale-aware error control, and explicit learning of short-term epidemic
changes.

\subsection{Baseline Models}
\label{subsec:baselines}

Epi-STAGE-Net was compared with three reference approaches: persistence,
a gated recurrent unit (GRU) network \cite{cho2014learning}, and a long
short-term memory (LSTM) network \cite{hochreiter1997long}. To ensure a
consistent comparison, the neural baselines followed the same forecasting
pipeline as Epi-STAGE-Net, including the same chronological data split,
preprocessing procedure, 12-week historical input window, and four-week
direct multi-horizon prediction task. Consequently, differences in
forecasting performance are not attributable to differences in the
available historical information or prediction horizon.

\paragraph{Persistence.}
The persistence baseline assumes that the most recently observed
age-specific notification rate remains unchanged throughout the forecast
horizon,

\begin{equation}
\widehat{y}_{c,t+h}^{(a)}
=
y_{c,t}^{(a)},
\qquad h=1,\ldots,4.
\label{eq:persistence}
\end{equation}

Persistence provides a relevant short-term reference because epidemic
surveillance series often exhibit substantial temporal autocorrelation.

\paragraph{GRU and LSTM:}
The GRU and LSTM baselines learn temporal dependencies from the same historical epidemic sequences and directly generate the four-week forecast. Their gated recurrent mechanisms make them established reference architectures for sequence modelling and time-series forecasting \cite{hochreiter1997long,cho2014learning}. Unlike
Epi-STAGE-Net, however, these models do not explicitly perform
graph-based message passing between epidemiological age groups.
They therefore provide appropriate temporal baselines for assessing whether the explicit modelling of cross-age relational dependencies provides additional predictive information beyond recurrent temporal modelling alone.

\subsection{Evaluation Protocol}
\label{subsec:evaluation_protocol}

Forecasts were evaluated on the original notification-rate scale using
mean absolute error (MAE), root mean squared error (RMSE), and the
coefficient of determination ($R^2$). Only observed targets from the
held-out test period were included in metric calculations. For $N$
evaluated observations,

\begin{equation}
\mathrm{MAE}
=
\frac{1}{N}
\sum_{i=1}^{N}
|y_i-\widehat{y}_i|,
\qquad
\mathrm{RMSE}
=
\sqrt{
\frac{1}{N}
\sum_{i=1}^{N}
(y_i-\widehat{y}_i)^2
},
\label{eq:error_metrics}
\end{equation}

and

\begin{equation}
R^2
=
1-
\frac{
\sum_{i=1}^{N}(y_i-\widehat{y}_i)^2
}{
\sum_{i=1}^{N}(y_i-\overline{y})^2
}.
\label{eq:r2}
\end{equation}

MAE quantifies the average absolute forecast deviation, while RMSE places
greater emphasis on large errors. The coefficient of determination
measures the fraction of observed variability explained by the forecasts.
Because $R^2$ compares prediction error with variability around the
observed mean, negative values may occur for difficult country-specific
series with limited temporal variability.

In addition to overall performance, forecasts were evaluated separately
by country, epidemiological age group, and forecast horizon. This
stratified analysis was used to characterize geographical and demographic
heterogeneity and to determine how predictive accuracy changes from
Week~1 to Week~4. Observed--predicted agreement was additionally
characterized using Pearson's correlation coefficient, while variation
across the three independent Epi-STAGE-Net runs was used to assess
sensitivity to random initialization.

\begin{table}[t]
\centering
\caption{Configuration of the final Epi-STAGE-Net model.}
\label{tab:configuration}
\begin{tabular}{lc}
\hline
\textbf{Parameter} & \textbf{Value} \\
\hline
Historical window       & 12 weeks \\
Forecast horizon        & 4 weeks \\
Age-group nodes         & 6 \\
Node features           & 5 \\
Temporal features       & 2 \\
Hidden dimension        & 48 \\
Country embedding       & 8 \\
Dropout                 & 0.25 \\
Batch size              & 32 \\
Optimizer               & AdamW \\
Initial learning rate   & $5\times10^{-4}$ \\
Weight decay            & $10^{-4}$ \\
Maximum epochs          & 50 \\
Gradient clipping       & 1.0 \\
LR reduction factor     & 0.5 \\
LR scheduler patience   & 4 epochs \\
Early-stopping patience & 8 epochs \\
Age graph               & Fully connected \\
Random seeds            & 42, 7, 123 \\
\hline
\end{tabular}
\end{table}
\section{Results}
\label{sec:results}

\subsection{Overall Forecasting Performance}
\label{subsec: performance}

Table~\ref{tab:overall_results} compares Epi-STAGE-Net with the persistence, GRU, and LSTM baselines on the held-out 2023 test period. Epi-STAGE-Net achieved the best overall performance across all three evaluation metrics, with an MAE of 24.158, RMSE of 49.366, and $R^2$ of 0.690.

\begin{table}[H]
\centering
\begin{tabular}{lccc}
\hline
\textbf{Model} & \textbf{MAE} & \textbf{RMSE} & $\mathbf{R^2}$ \\
\hline
Persistence       & 26.341 & 64.137 & 0.477 \\
LSTM              & 33.106 & 65.491 & 0.455 \\
GRU               & 29.543 & 57.391 & 0.581 \\
\textbf{Epi-STAGE-Net} &
\textbf{24.158} &
\textbf{49.366} &
\textbf{0.690} \\
\hline
\end{tabular}
\caption{Overall forecasting performance on the held-out 2023 test period. Lower MAE and RMSE and higher $R^2$ indicate better performance.}
\label{tab:overall_results}
\end{table}

Relative to persistence, Epi-STAGE-Net reduced MAE by approximately 8.3\% and RMSE by approximately 23.0\%. The improvement in $R^2$ from 0.477 to 0.690 further indicates that the proposed model captures a substantially larger fraction of the variability in the held-out epidemic
trajectories.
Compared with the recurrent baselines, Epi-STAGE-Net also achieved lower errors than both GRU and LSTM. In particular, although the GRU baseline provided a higher $R^2$ than persistence, its MAE and RMSE remained above those of Epi-STAGE-Net. The LSTM did not outperform persistence in this experiment. These results indicate that increasing temporal model
complexity alone is insufficient; explicitly modeling interactions among age groups together with country and temporal context provides additional predictive information.
\subsection{Country-Level Forecasting Performance}
\label{subsec:country_results}

\begin{figure*}[h]
    \centering

    \begin{minipage}[t]{0.47\textwidth}
        \centering
        \includegraphics[width=\linewidth]{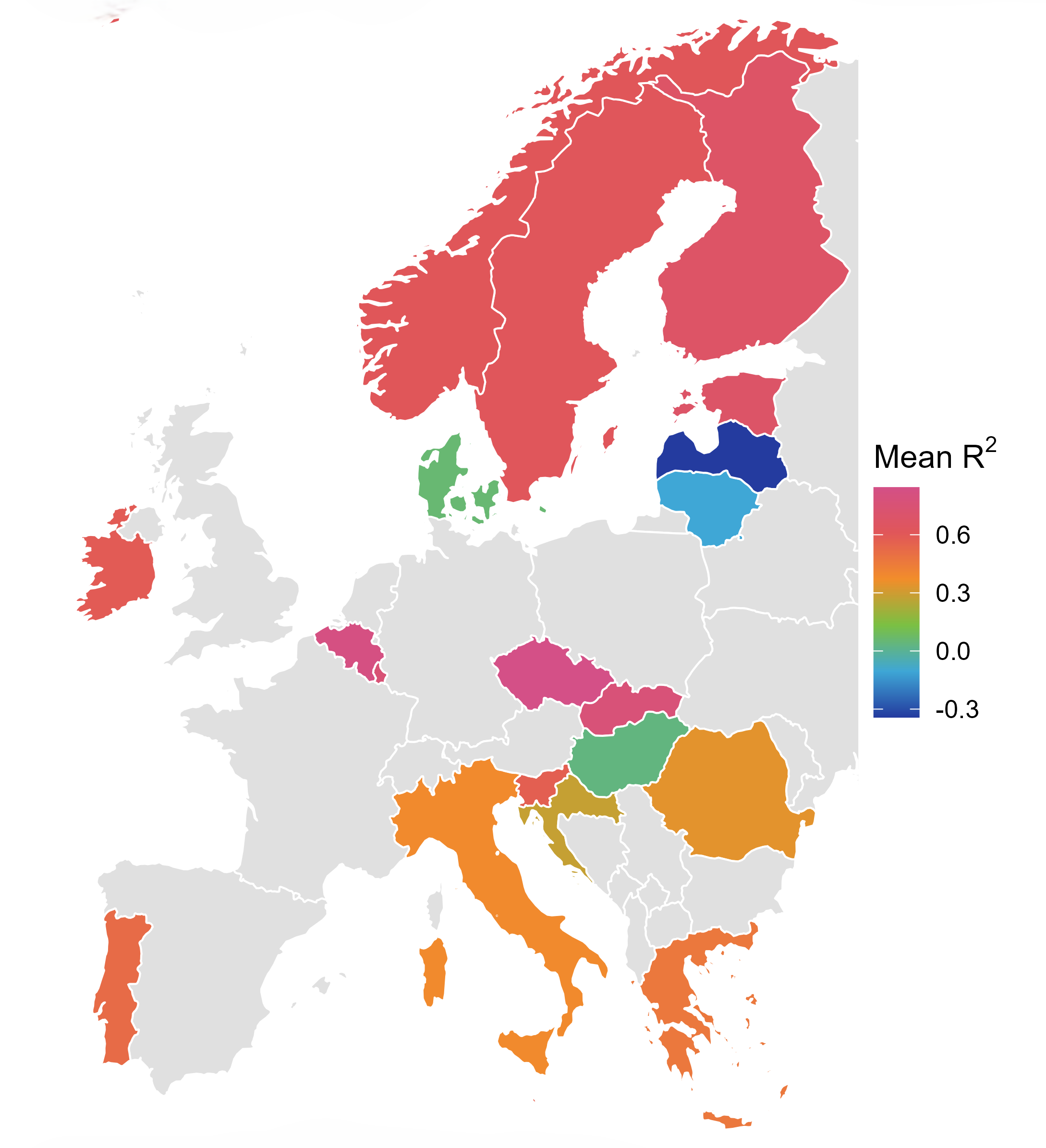}

        \vspace{1mm}
        \textbf{(A)}
    \end{minipage}
    \hfill
    \begin{minipage}[t]{0.47\textwidth}
        \centering
        \includegraphics[width=\linewidth]{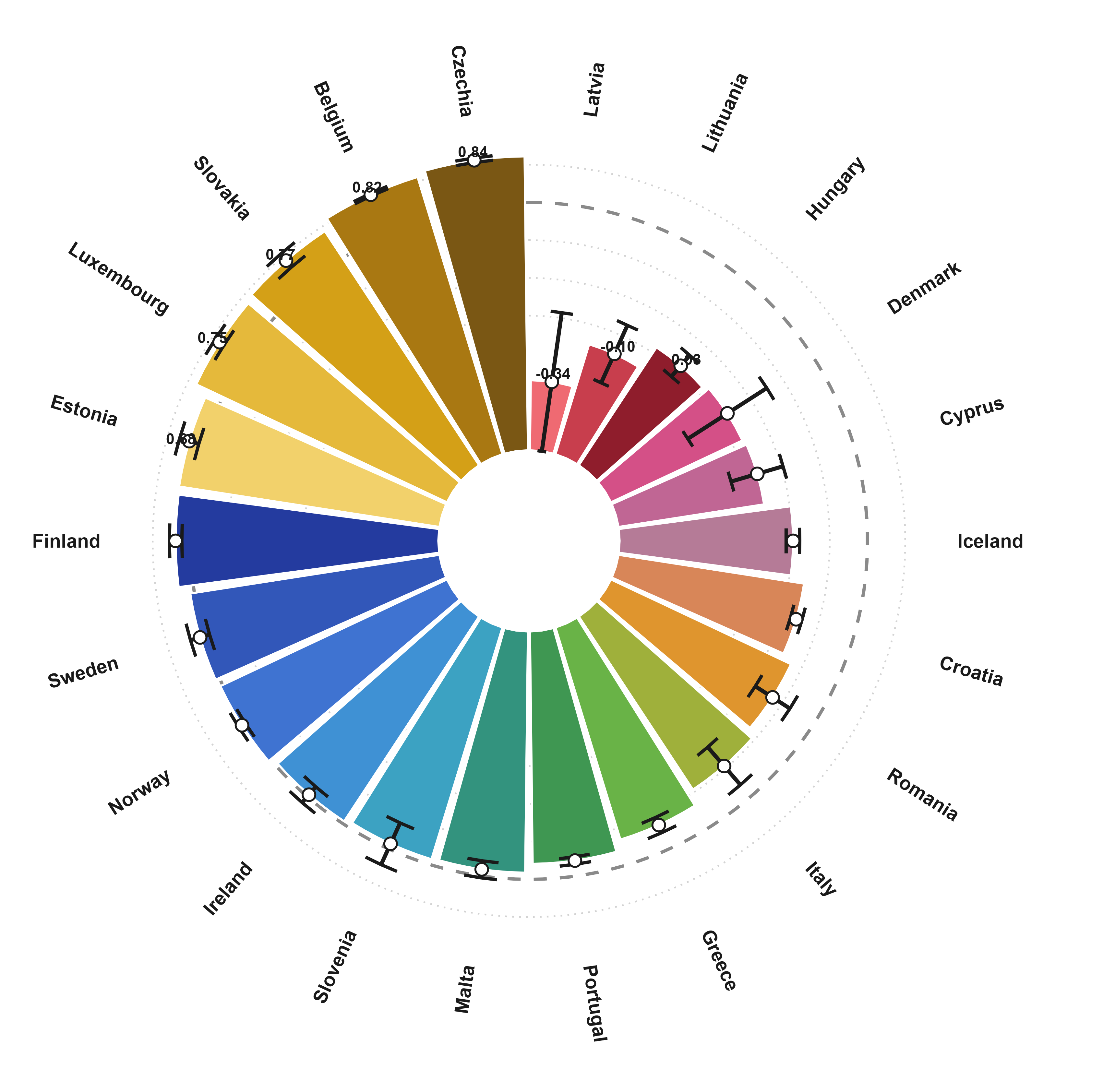}

        \vspace{1mm}
        \textbf{(B)}
    \end{minipage}

    \caption{
    \textbf{Country-level forecasting performance of Epi-STAGE-Net
    on the held-out 2023 test period.}
    \textbf{(A)} Geographical distribution of the mean country-specific
    test $R^2$ across seeds 42, 7, and 123; countries displayed in grey
    were not included in the high-coverage analysis.
    \textbf{(B)} Circular ranking of country-specific mean test $R^2$.
    Black intervals indicate the sample standard deviation across the three
    independent training seeds, and the dashed ring marks $R^2=0.6$.
    }
    \label{fig:country_performance}
\end{figure*}

To assess geographical heterogeneity in predictive performance, we
evaluated Epi-STAGE-Net separately for each of the 22 countries included in the high-coverage European dataset. Figure~\ref{fig:country_performance}
summarizes the country-level results using two complementary
representations: a geographical map of mean test $R^2$ and a circular
country-wise ranking with variability across the three random seeds.

Considerable heterogeneity in forecasting performance was observed across countries (Fig.~\ref{fig:country_performance}). The strongest predictive performance was obtained for Czechia and Belgium, with mean test $R^2$ values of approximately 0.84 and 0.82, respectively. Slovakia and Luxembourg also showed strong performance, with mean $R^2$ values of
approximately 0.77 and 0.75.

The geographical distribution demonstrates that forecasting performance was not spatially uniform across Europe. While Epi-STAGE-Net captured a substantial fraction of the temporal variation for many countries, a smaller subset remained considerably more difficult to forecast. In particular, Lithuania and Latvia exhibited negative mean $R^2$ values. Such values indicate that the squared forecast error exceeded the
country-specific variability around the observed mean and should therefore be interpreted jointly with the corresponding trajectory and error-based metrics.

The uncertainty intervals in Fig.~\ref{fig:country_performance} additionally illustrate the sensitivity of country-level performance to random initialization. For most countries, performance remained relatively stable across the three independently trained models, whereas larger intervals for
selected countries indicate greater seed-dependent variability.

\subsection{Age- and Horizon-Specific Forecasting Performance}
\label{subsec:age_horizon_results}

We next examined whether forecasting performance varied across demographic groups and prediction horizons. These analyses are particularly relevant to Epi-STAGE-Net because the model explicitly preserves the age structure of the surveillance data and simultaneously predicts all four future weeks within a direct multi-horizon forecasting framework.

\subsubsection{Age-specific performance}

\begin{figure}[H]
    \centering
    \includegraphics[width=0.96\textwidth]{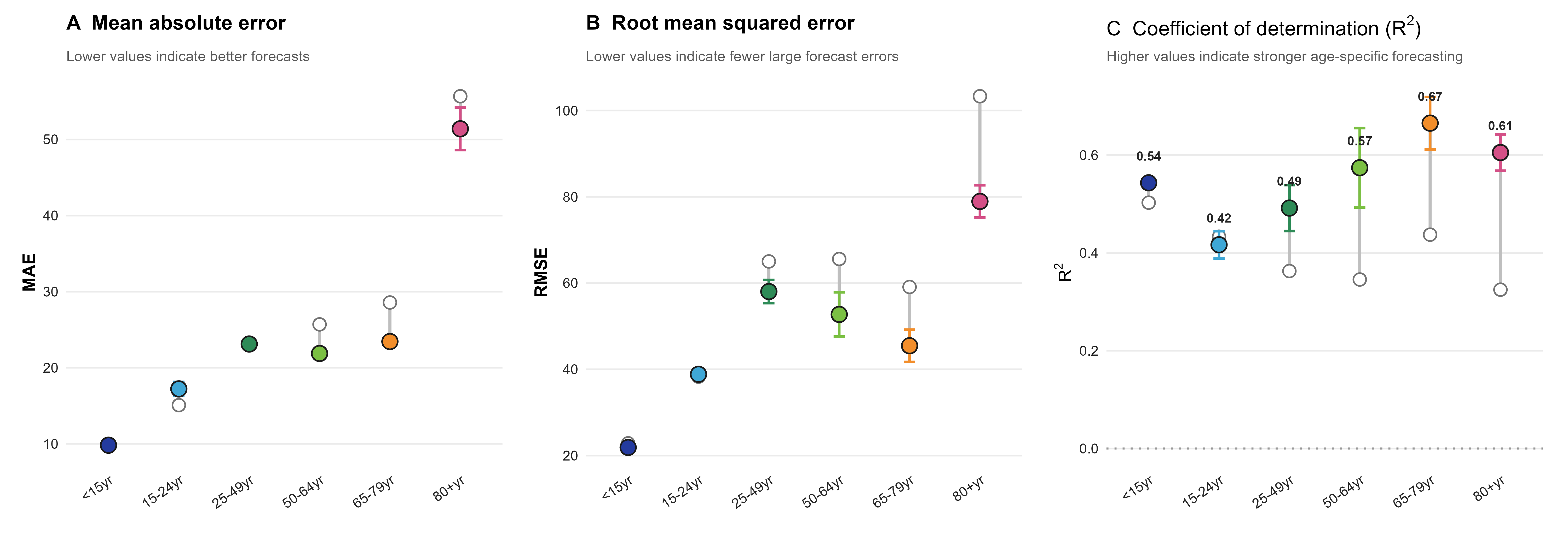}
    \caption{\textbf{Age-specific forecasting performance of
    Epi-STAGE-Net on the held-out 2023 test period.}
    \textbf{(A)} Mean absolute error (MAE),
    \textbf{(B)} root mean squared error (RMSE), and
    \textbf{(C)} coefficient of determination ($R^2$) across the six epidemiological age groups.}
    \label{fig:age_performance}
\end{figure}

Figure~\ref{fig:age_performance} reports MAE, RMSE, and $R^2$ separately for the six epidemiological age groups. Forecasting performance varied substantially across demographic strata. The lowest absolute errors were observed for the $<15$ year group, whereas error magnitude generally increased in the older age groups. The $80+$ population exhibited the largest MAE and RMSE, reflecting the substantially larger and more variable
notification rates observed in this demographic group.

\FloatBarrier

Importantly, larger absolute errors in the older age groups did not necessarily correspond to poorer ability to reproduce temporal variation. The age-specific $R^2$ values ranged from 0.42 to 0.67, with the strongest performance observed for the 65--79 year group ($R^2=0.67$), followed by the $80+$ group ($R^2=0.61$) and the 50--64 year group ($R^2=0.57$).
The lowest $R^2$ was observed for the 15--24 year group ($R^2=0.42$).
This distinction highlights the importance of considering scale-dependent error measures together with variance-normalized measures when evaluating age-stratified epidemic forecasts.

Epi-STAGE-Net also generally improved upon persistence across the
age-specific evaluation, although the magnitude of the improvement varied between demographic groups. Overall, these results indicate that the model retains predictive information across all six age groups rather than obtaining its aggregate performance from only one demographic stratum.

\subsubsection{Forecast-horizon performance}

\begin{figure}[H]
    \centering
    \includegraphics[width=0.96\textwidth]{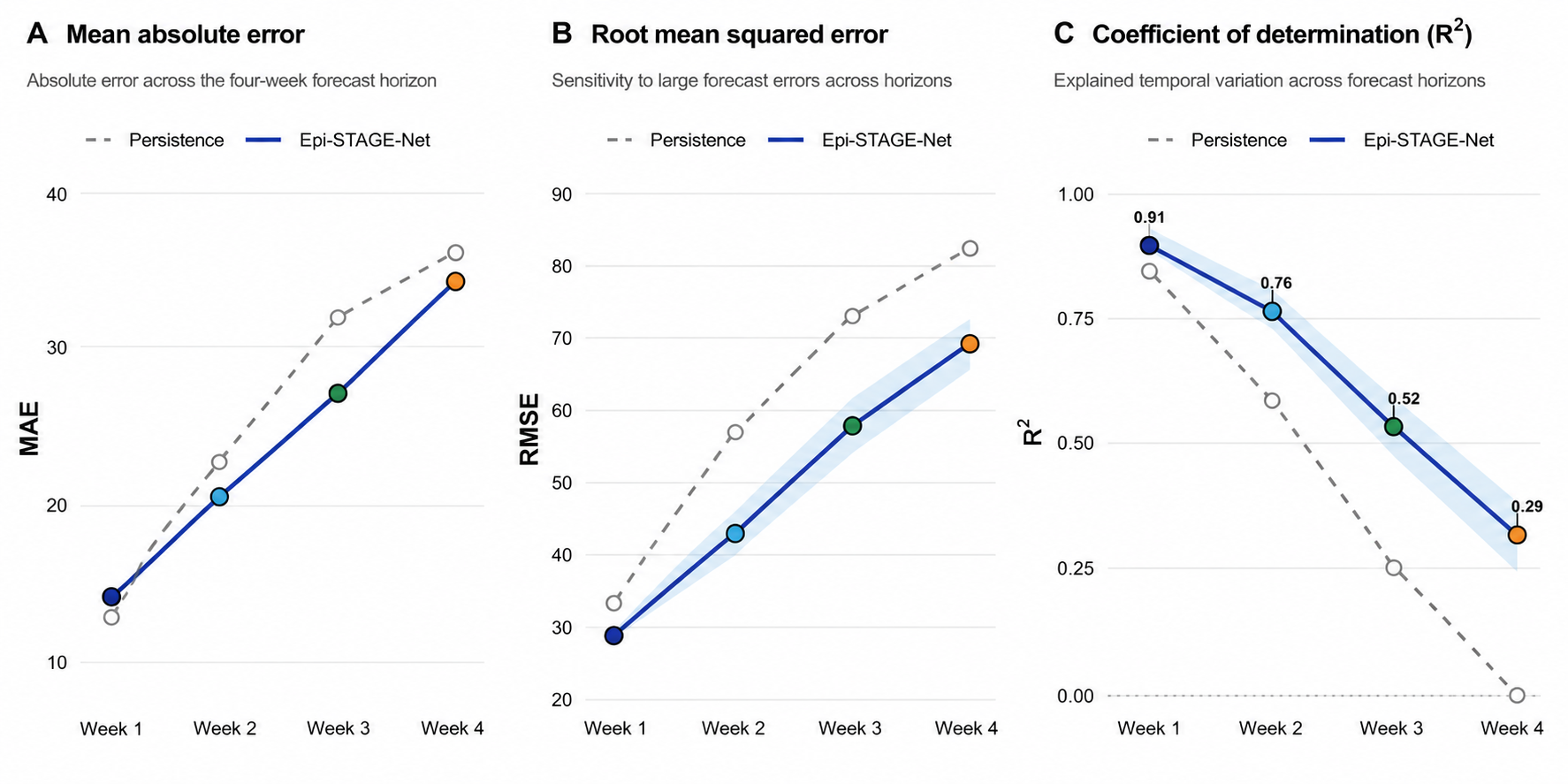}
    \caption{\textbf{Forecast-horizon performance of Epi-STAGE-Net
    on the held-out 2023 test period.}
    \textbf{(A)} MAE,
    \textbf{(B)} RMSE, and
    \textbf{(C)} $R^2$ for prediction horizons from Week~1 to Week~4. Solid lines denote Epi-STAGE-Net and dashed grey lines denote persistence. Shaded regions represent variability across the three independently trained Epi-STAGE-Net models.}
    \label{fig:horizon_performance}
\end{figure}

The effect of increasing forecast distance is shown in
Fig.~\ref{fig:horizon_performance}. As expected, forecasting became
progressively more difficult from Week~1 to Week~4. Both MAE and RMSE
increased with forecast horizon, reflecting the growing uncertainty
associated with predicting epidemic activity further into the future.

\FloatBarrier

The decline with forecast horizon is particularly clear in terms of explained temporal variation. Epi-STAGE-Net achieved an $R^2$ of 0.91 at Week~1 and 0.76 at Week~2, before decreasing to 0.52 at Week~3 and 0.29 at Week~4. Despite this expected degradation, the model retained positive predictive skill throughout the complete four-week forecasting window.

The comparison with persistence becomes increasingly important at longer horizons. While the two approaches were relatively close at Week~1, persistence deteriorated substantially as the forecast horizon increased, with its $R^2$ approaching zero by Week~4. Epi-STAGE-Net, in contrast, maintained an $R^2$ of 0.29 at the four-week horizon and exhibited lower MAE and RMSE than persistence at the later forecast horizons. This suggests that the learned spatio-temporal representation provides increasing value when forecasts extend beyond the immediate future.
Taken together, the age- and horizon-specific analyses demonstrate two complementary properties of Epi-STAGE-Net: the model retains predictive skill across heterogeneous demographic groups and its advantage over a naive persistence strategy becomes particularly evident as the forecasting horizon increases.

\subsection{Observed--Predicted Agreement}
\label{subsec:agreement_results}

\begin{figure}[H]
    \centering
    \includegraphics[width=0.88\textwidth]{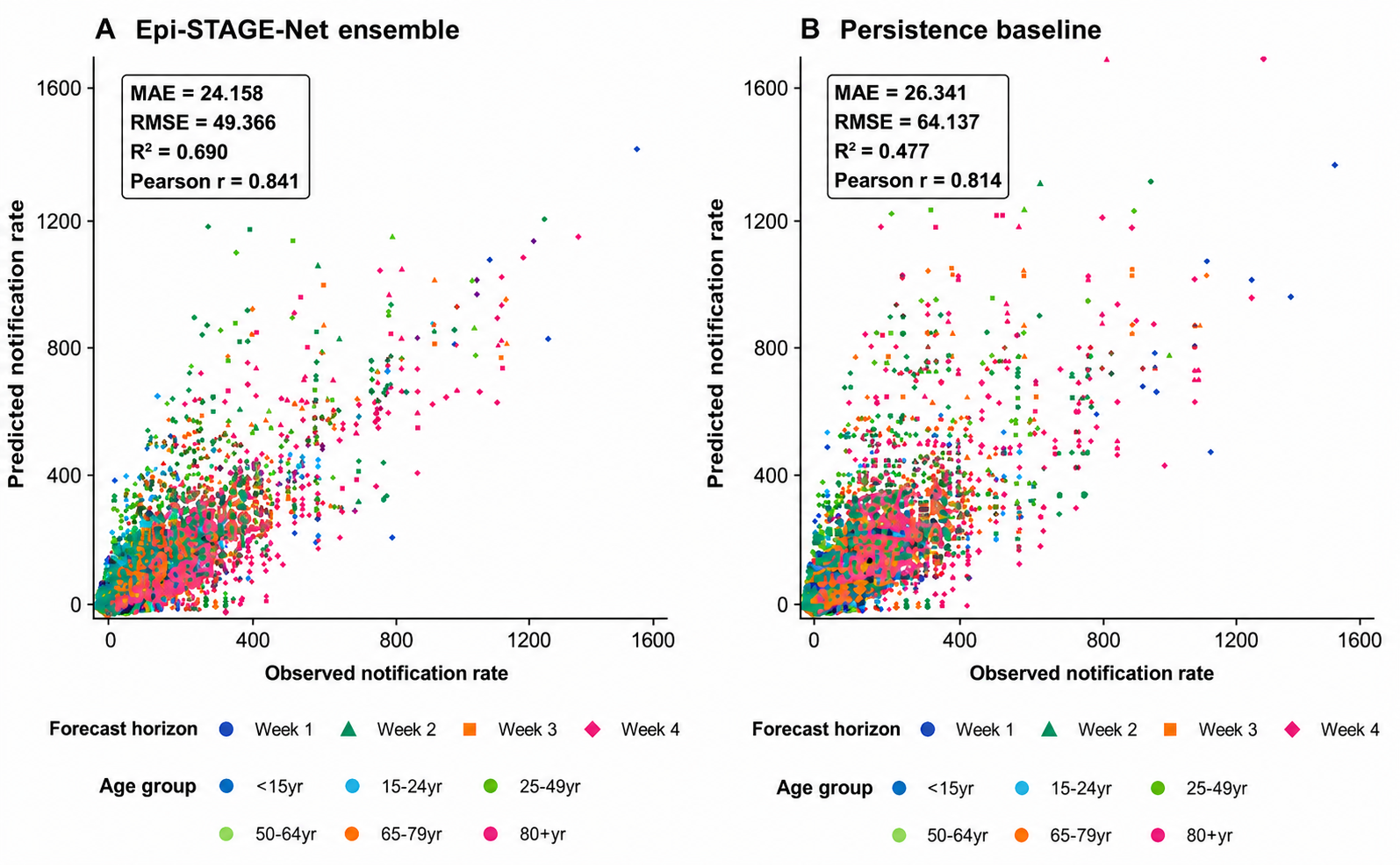}
    \caption{\textbf{Observed versus predicted COVID-19 notification rates during the held-out 2023 test period.}
    \textbf{(A)} Three-seed Epi-STAGE-Net ensemble and
    \textbf{(B)} persistence baseline. Marker shapes distinguish forecast horizons from Week~1 to Week~4, while colours denote the six epidemiological age groups. MAE, coefficient of determination ($R^2$), and Pearson correlation ($r$) are reported for each forecasting approach.}
    \label{fig:observed_predicted}
\end{figure}

To complement the aggregate and stratified performance analyses, we examined the direct agreement between observed and predicted notification rates across the complete held-out 2023 test set. Figure~\ref{fig:observed_predicted} shows all observed--predicted pairs across countries, age groups, and forecast horizons for Epi-STAGE-Net and the persistence baseline.

\FloatBarrier
Epi-STAGE-Net exhibited stronger overall agreement with the observed notification rates than persistence. The ensemble achieved an MAE of 23.94, $R^2=0.665$, and Pearson correlation $r=0.841$, compared with an MAE of 26.34, $R^2=0.477$, and $r=0.814$ for persistence. Thus, Epi-STAGE-Net simultaneously reduced the average absolute prediction error and captured a larger proportion of the variability in the observed
notification rates.

The distribution of points further illustrates the heterogeneity of the forecasting problem. Observations span a broad range of notification-rate magnitudes and include multiple demographic groups and prediction horizons. Despite this heterogeneity, the Epi-STAGE-Net predictions show stronger correspondence with the observations than the persistence forecasts, particularly when epidemic activity changes over the multi-week forecasting period.

Overall, the observed--predicted analysis supports the preceding
country-, age-, and horizon-specific results. Epi-STAGE-Net provides consistent predictive improvements over persistence while preserving useful forecasting skill across heterogeneous European epidemic conditions.

\section{Discussion}
\label{sec:discussion}

This study introduced Epi-STAGE-Net, an age-structured spatio-temporal graph neural network for direct multi-horizon forecasting of COVID-19 notification rates across European countries. On the held-out 2023 test period, Epi-STAGE-Net outperformed persistence and the recurrent GRU and
LSTM baselines in the overall evaluation, while retaining predictive skill across heterogeneous countries, age groups, and forecast horizons. These results suggest that combining temporal epidemic dynamics with explicit cross-age relational learning provides useful forecasting information
beyond temporal modelling alone.

A central distinction of Epi-STAGE-Net is the use of epidemiological age groups, rather than geographical regions, as graph nodes. Existing epidemic STGNNs have predominantly represented geographical units and learned spatial dependencies between them. STAN combines graph attention with
epidemic-dynamics information across geographical locations
\cite{gao2021stan}, while Croft et al.~\cite{croft2023forecasting}
combine recurrent temporal modelling with graph attention across Dutch municipalities. Dynamic adaptive and multi-scale approaches have further extended this idea by learning evolving or hierarchical spatial relationships \cite{dynamicadaptive2023,qiu2024msgnn}, while STG-Net
integrates multivariate spatio-temporal information for COVID-19 prediction \cite{song2023stgnet}. Epi-STAGE-Net provides a complementary perspective: demographic heterogeneity is represented directly through age-group message passing, while country and temporal context allow the same model to operate
across heterogeneous national epidemic trajectories. This formulation is particularly relevant because age-specific epidemic
series are interdependent and can differ substantially in magnitude and temporal behaviour, consistent with extensive epidemiological evidence of strongly age-assortative and heterogeneous population mixing
\cite{mossong2008social,prem2017projecting,prem2021projecting}.

The stratified analyses provide further insight into this behavior. Forecasting accuracy varied across age groups and countries, emphasizing the heterogeneity of European surveillance data. In particular, larger absolute errors in older age groups were accompanied by meaningful $R^2$ values, illustrating why scale-dependent metrics such as MAE and RMSE should be interpreted together with measures of explained variation.
Performance also declined as the forecasting horizon increased, as
expected in multi-step time-series forecasting, where uncertainty and forecasting difficulty generally increase as predictions extend further from the observed history \cite{benidis2022deep,lim2021temporal}. Nevertheless, Epi-STAGE-Net retained predictive skill through Week~4, whereas persistence deteriorated more rapidly. Since the recurrent baselines were evaluated under the same 12-week input and direct four-week forecasting formulation, the advantage
of Epi-STAGE-Net cannot be attributed simply to avoiding recursive
forecasting; rather, the results support the contribution of explicitly modelling dependencies among age groups. Country-level variability further indicates that a shared European model can learn transferable structure, although forecasting difficulty remains strongly dependent on national epidemic and surveillance characteristics.

Several limitations should be acknowledged. First, notification rates are influenced by testing behaviour, reporting practices, delays, and changes in surveillance policy and therefore do not perfectly represent underlying infection incidence. Second, the fully connected age graph provides flexible information exchange between demographic groups, but its connectivity is fixed; future work could investigate adaptive graph structures or incorporate time-varying empirical contact information.
Third, the present evaluation is restricted to COVID-19, and validation on other age-dependent respiratory infections, such as influenza or respiratory syncytial virus, would provide a stronger assessment of generalizability. Finally, the observed variation across countries and longer forecast horizons suggests that additional epidemiological covariates, mobility, vaccination, seasonality, and uncertainty-aware prediction could further improve robustness.

Overall, the findings support age structure as a useful relational
representation for graph-based epidemic forecasting. Epi-STAGE-Net shows that spatio-temporal epidemic learning need not represent relational structure exclusively through geographical connectivity: interactions among epidemiologically meaningful population groups can also provide useful structure for multi-country forecasting.

\section{Conclusion}
\label{sec:conclusion}

This study introduced Epi-STAGE-Net, an age-structured spatio-temporal graph neural network for direct multi-horizon forecasting of age-specific COVID-19 notification rates across European countries. Rather than representing graph nodes solely as geographical regions, Epi-STAGE-Net models epidemiological age groups as interacting nodes, allowing information to propagate across demographic strata while temporal dynamics and country-specific context are learned jointly.
The framework predicts four future epidemiological weeks directly from a 12-week observation window, avoiding recursive forecasting across successive horizons.

Evaluation on the chronologically held-out 2023 period demonstrated that Epi-STAGE-Net provides more accurate forecasts than persistence and the recurrent GRU and LSTM baselines. The model retained predictive skill across heterogeneous countries and all six age groups, while the horizon-specific analysis showed that its advantage over persistence became particularly evident at longer forecast horizons. Although forecasting accuracy decreased as the prediction horizon increased,
Epi-STAGE-Net continued to capture useful temporal variation at Week~4, when the predictive performance of persistence had largely deteriorated. Together, these findings indicate that explicitly modelling demographic dependencies can provide useful information for multi-week epidemic forecasting beyond that contained in recent temporal observations alone.

More broadly, the results demonstrate that graph structure in epidemic forecasting need not be restricted to geographical connectivity. Epidemiologically meaningful population structure, such as interactions between age groups, can also provide a useful relational representation for spatio-temporal learning. Future work will investigate dynamic age-group connectivity, additional epidemiological and behavioural covariates, uncertainty-aware forecasts, and evaluation across other age-dependent infectious diseases. Such extensions could further improve the robustness and generalizability of Epi-STAGE-Net for population-level epidemic forecasting.

\section*{Generative AI Use Disclosure}

In accordance with responsible publication practices, the
authors disclose the following use of generative AI tools
during the preparation of this manuscript. The AI assistant
was used for the following specific
purposes: grammatical proofreading and sentence-level
rephrasing of draft text written by the authors; \LaTeX{}
formatting assistance for equations, tables, and figure code; which were subsequently reviewed, modified, and
validated by the authors.

\bibliographystyle{unsrt}
\bibliography{references}
\end{document}